\documentclass[10pt,twocolumn,letterpaper]{article}
\usepackage[pagenumbers]{cvpr}

\usepackage[T1]{fontenc}
\usepackage{algorithm}
\usepackage{algorithmic}
\usepackage{multirow}
\usepackage{placeins}
\usepackage{pgfplots}
\pgfplotsset{compat=1.18}
\usetikzlibrary{calc}

\definecolor{cvprblue}{rgb}{0.21,0.49,0.74}
\usepackage[pagebackref,breaklinks,colorlinks,allcolors=cvprblue]{hyperref}
\hypersetup{
	pdftitle={TraNeRF: Fast Transmittance-Based Rendering of Neural Radiance Fields},
	pdfauthor={Mohammad Ali Moghimi, Mostafa Tavassolipour, Reshad Hosseini},
	pdfkeywords={neural radiance fields, volume rendering, novel view synthesis, efficient sampling}
}

\title{TraNeRF: Fast Transmittance-Based Rendering of Neural Radiance Fields}
\author{%
	Mohammad Ali Moghimi\qquad Mostafa Tavassolipour\qquad Reshad Hosseini\\
	School of Electrical and Computer Engineering,
	University of Tehran, Tehran, Iran\\
	{\small\texttt{\{mamoghimi, tavassolipour, reshad.hosseini\}@ut.ac.ir}}
}
\date{}

\begin{document}
	\maketitle
	\begingroup
	\renewcommand{\thefootnote}{}%
	\footnotetext{Project page: \url{https://fornacis-202.github.io/TraNeRF/}}%
	\endgroup
	\begin{abstract}
		Neural Radiance Fields (NeRFs) enable high-quality novel view synthesis but require hundreds of samples per pixel, making rendering computationally expensive. In this paper, we present TraNeRF, a novel method that accelerates rendering by drastically reducing the number of samples per ray. Our approach builds on the observation that the contribution of a ray segment to the final colour is determined by the difference in transmittance between its endpoints. This allows us to efficiently locate contributing intervals using a binary search-like sampling strategy that recursively subdivides the ray, evaluating transmittance at endpoints and skipping intervals with negligible transmittance variation. To make transmittance evaluation computationally efficient, we represent density as the derivative of a learnable representation. By the fundamental theorem of calculus, this allows the transmittance of any point along a ray to be computed with only two representation evaluations. We first validate TraNeRF as a standalone scene representation, where it renders $10\times$ faster than NeRF with roughly half as many parameters, at some cost in image quality. We then use TraNeRF as a proposal representation in existing proposal sampling pipelines, where it consistently reduces rendering time relative to occupancy grid and standard proposal sampling while achieving comparable or better rendering quality in most cases.
	\end{abstract}
	
	\section{Introduction}
\label{sec:intro}
\begin{figure}[t]
	\centering
	\includegraphics[width=0.9\linewidth]{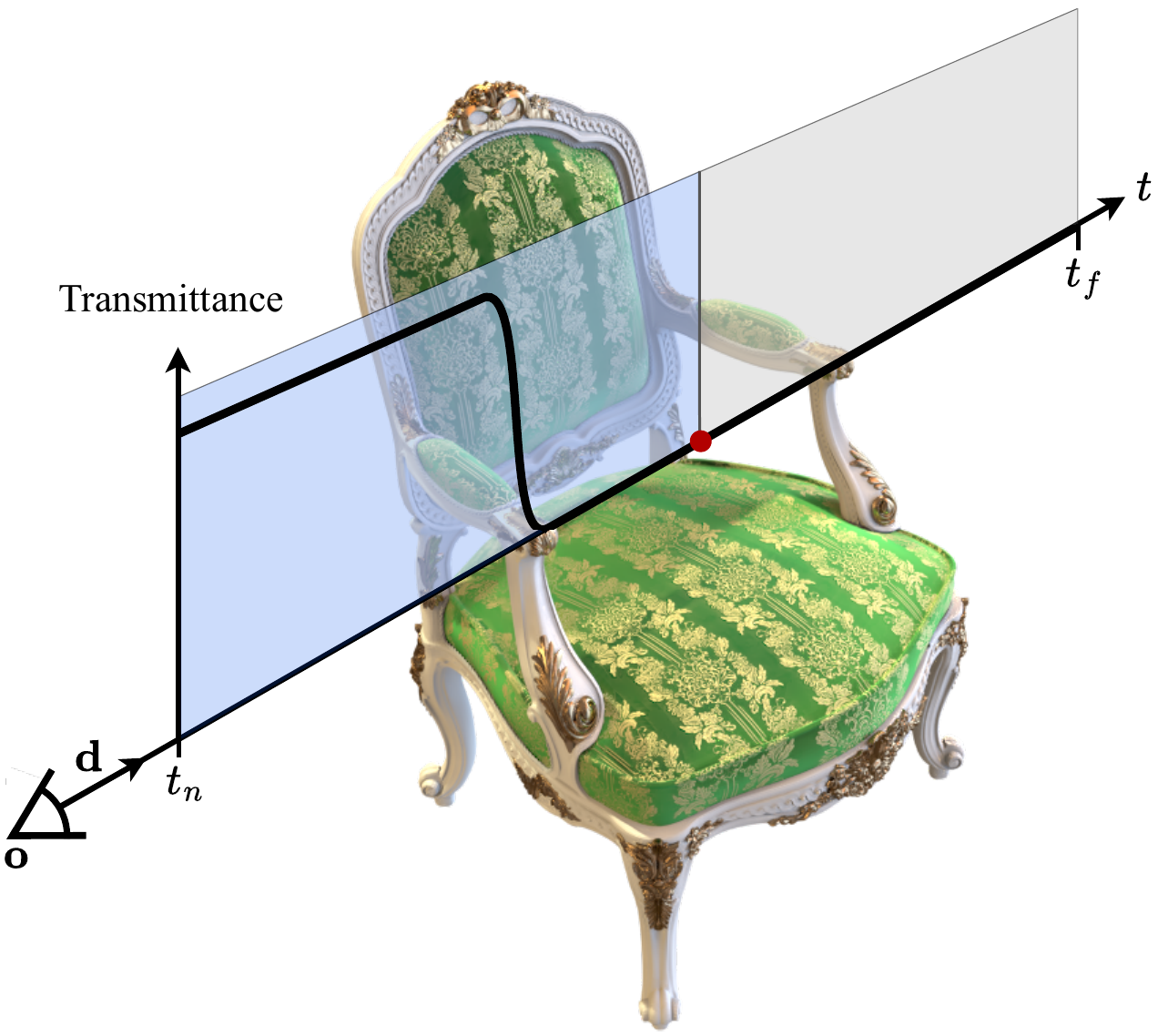}
	\caption{The red circle shows a transmittance evaluation point along the ray. In this example, evaluating transmittance only once at the midpoint of the ray bounds reveals that the transmittance remains constant over the second half of the domain (grey region), allowing it to be safely discarded. The remaining half of the ray (blue region) can then be recursively refined until a desired resolution is reached.}
	\label{fig:chair_tr}
\end{figure}
\looseness=-1
Neural Radiance Fields (NeRFs)~\cite{mildenhall2020nerf} have emerged
as a prominent approach to novel view synthesis (NVS). They represent a scene as a continuous function, known as radiance field, which enables photo-realistic rendering from arbitrary viewpoints. Although NeRF and its variants have demonstrated impressive results across a variety of view synthesis tasks, rendering an image can be computationally expensive, requiring hundreds of samples from the radiance field to calculate the final colour of each pixel. Therefore, a large body of research has focused on accelerating radiance field rendering.

Several works have successfully reduced the computational cost by adopting explicit representations~\cite{yu_and_fridovichkeil2021plenoxels, SunSC22, kplanes_2023, barron2023zipnerf, kerbl3Dgaussians}. Instead of representing the radiance field with a neural network, they rely on representations that are fast to query. While these methods can achieve real-time frame rates, they typically incur significant storage cost, scale poorly with scene complexity, and lose the generalisation benefits of implicit neural fields.

An alternative and complementary strategy focuses on efficient sampling~\cite{mueller2022instant, barron2022mip360, li2023nerfacc}, which aims to allocate samples across space proportional to their contribution to the final rendering. The core intuition behind these methods is that a large portion of the space along a ray is either empty or occluded, contributing nothing to the final pixel colour. Hence, by concentrating samples near visible surfaces, the number of samples per ray can be substantially reduced. Unlike representation-specific acceleration techniques, efficient sampling is largely representation-agnostic, allowing it to be combined with advances in scene representation rather than compete with them. 


In this work, we introduce a novel method to accelerate radiance field rendering that substantially reduces the number of samples required per ray. Our method is built upon a key observation from the volume rendering equation, where the contribution of any ray segment to the final ray colour is exactly equal to the difference in transmittance between its endpoints. This indicates that we can determine the contribution of any interval of arbitrary length using only two transmittance evaluations at its endpoints, offering a significant computational advantage over methods that rely on dense sampling of occupancy or density according to the highest-frequency components of the signal to estimate the contribution of each interval. 

Since most of the space along a ray is empty or occluded—where transmittance remains constant, we can skip large intervals of non-contributing space by evaluating transmittance only at a few locations (see Figure~\ref{fig:chair_tr} for visualisation). To achieve this, our main contribution is a non-uniform, binary search-like sampling strategy. This strategy recursively subdivides the ray, evaluating transmittance at the endpoints and immediately skipping any intervals where the transmittance variation falls below a threshold. This quickly localises intervals that contribute meaningfully to the final ray colour, while skipping non-contributing empty and occluded space.

A key challenge, however, is the computational cost of repeatedly evaluating the transmittance. Each evaluation traditionally requires numerous evaluations from the scene representation to numerically integrate the volume density and is also prone to undersampling errors. To overcome this, we use an integral representation of the density, inspired by AutoInt~\cite{lindell2021autoint}. We represent the density as the derivative of a learnable representation and use this density to optimise the representation's parameters. Then, by the fundamental theorem of calculus, any definite integral of density can be computed with only two evaluations from the representation, independent of the ray segment's complexity or length. We approximate the derivative numerically, which is not only more computationally efficient and less memory-intensive than analytical differentiation but also offers greater flexibility in representation choice, enabling the use of complex representations with intractable or piecewise derivatives.

We demonstrate our method in two settings. First, as a standalone scene representation to validate the core mechanism, TraNeRF renders roughly $10\times$ faster than NeRF while using roughly half as many parameters, although with some trade-off in image quality. Second, as a proposal representation within existing proposal sampling pipelines, our method consistently outperforms both occupancy grid and standard proposal sampling in rendering speed while achieving comparable or better rendering quality in most cases.

	\section{Related work}
\label{sec:related work}
\paragraph{Accelerating NeRF through representation}
A significant body of research mitigates NeRF's computational cost by replacing the monolithic MLP with faster data structures. Plenoxels~\cite{yu_and_fridovichkeil2021plenoxels} and DVGO~\cite{SunSC22} leveraged voxel grids, demonstrating that optimising density and colour in a sparse grid could drastically reduce training times. To address the cubic memory scaling of 3D grids, tensor decomposition methods like TensoRF~\cite{Chen2022ECCV} and K-Planes~\cite{kplanes_2023} proposed more compact factorised representations. Other works explored different space partitioning schemes; KiloNeRF~\cite{Reiser2021ICCV} partitions a scene into regions represented by thousands of tiny, specialised MLPs, while others have exploited Voronoi diagrams~\cite{rebain2021derf} and tree structures~\cite{yu2021plenoctrees}. Hybrid models have also proven effective, most notably Instant-NGP~\cite{mueller2022instant}, which uses a multi-resolution hash table to feed a small MLP, enabling real-time rendering after minutes of training. While these methods significantly accelerate NeRF, they generally trade speed for increased memory usage.

More recently, the field has shifted towards representations based on explicit geometric primitives. 3D Gaussian Splatting (3DGS)~\cite{kerbl3Dgaussians} has become a leading method, representing a scene as millions of anisotropic 3D Gaussians. By using a highly efficient, differentiable rasteriser instead of ray-marching, 3DGS achieves state-of-the-art quality with real-time rendering speeds. The success of this approach has inspired numerous follow-up works, including works that aim to improve storage cost and scalability, by compression~\cite{Niedermayr_2024_CVPR, tang2025neuralgs} or factorisation~\cite{10.1145/3664647.3681116}.

\paragraph{Efficient sampling}
\looseness=-1
A parallel line of work addresses computational cost by making the sampling process more efficient. These methods typically approximate the distribution of rendering weights along each ray and concentrate more samples in regions with higher estimated weight. In practice, the number of samples required by such approaches varies across methods and may even differ between training and inference.

To approximate the weight distribution. Some works use coarse geometry proxies, such as the coarse network in NeRF~\cite{mildenhall2020nerf}, or occupancy grid~\cite{Reiser2021ICCV,hedman2021snerg, mueller2022instant}. Similarly, the proposal network in Mip-NeRF 360~\cite{barron2022mip} represents volumetric density by a lightweight neural network that is trained by distilling the knowledge of the NeRF network. Other works employ sampling networks that take a ray as input and output the weight distribution or sample location along the ray in a single forward pass. Notable examples include Autoint~\cite{lindell2021autoint}, where the sampling network predicts the ray segment lengths, NeuSample~\cite{fang2021neusample} where it outputs discrete sample locations, AdaNeRF~\cite{kurz-adanerf2022}, where it estimates the weight distribution along a ray, and HyperReel~\cite{attal2023hyperreel}, where the network predicts a small set of geometric primitives per ray whose intersections with the ray determine the sample locations. An alternative approach uses external supervision to guide sampling. For instance, DoNeRF~\cite{neff2021donerf} utilises a depth oracle network, supervised by the ground truth depth, to constrain sampling to a narrow region around the expected surface. Despite their differences, nearly all efficient sampling techniques rely on auxiliary data structures to approximate the weight distribution along each ray.

\paragraph{Neural network integration techniques}
\looseness=-1
In general, analytical integration is a challenging process due to the lack of general symbolic rules and closed-form antiderivatives for most functions. Therefore, classical numerical methods such as quadrature and Monte Carlo integration remain widely used but introduce a trade-off between estimation variance and sampling cost. Previous works have obtained closed-form solutions for the integral of specific network architectures but often impose strong architectural constraints which may reduce the expressive power of the resulting models~\cite{9084130, https://doi.org/10.1111/cgf.14341, pmlr-v107-petrosyan20a}. Another paradigm is introduced by AutoInt~\cite{lindell2021autoint}, which directly represents the antiderivative by a neural network, whose derivative represents the target integrand. This approach offers more flexibility in network architecture and has inspired extensions in various domains, including neural point processes~\cite{pmlr-v211-zhou23a} and neural control variates~\cite{10.1145/3641519.3657395}. However, a key challenge of optimising such representation is the computational cost of backpropagation through the derivative computational graph, which requires second-order differentiation. To address this, our work uses a technique for optimising integral representations that avoids the need for higher-order derivatives, thereby significantly reducing the training cost.

	\section{Method}

In this section, we describe our rendering pipeline and our training procedure. 
\subsection{Formulation}
In volumetric rendering, the expected colour $C(\mathbf{r})$ of a ray $\mathbf{r}(t) = \mathbf{o} + t\,\mathbf{d}$, with camera origin $\mathbf{o}$ and direction $\mathbf{d}$, bounded by near and far bounds $t_n$ and $t_f$, is computed as
\begin{equation}
\begin{gathered}
C(\mathbf{r}) = \int_{t_n}^{t_f} T(t)\,\sigma(\mathbf{r}(t))\,c(\mathbf{r}(t),\mathbf{d})\,dt, 
\\
\text{with } \quad
T(t) = \exp\left(-\int_{t_n}^{t} \sigma(\mathbf{r}(s))\,ds\right),
\end{gathered}
\label{eq:volume_rendering}
\end{equation}
where $\sigma(\mathbf{x})$ denotes the volume density and $c(\mathbf{x}, \mathbf{d})$ the view-dependent RGB colour at position $\mathbf{x}$. A common assumption when discretising the rendering integral for numerical computation is that volume density and colour are piecewise constant along a ray. If the ray is partitioned into $k$ intervals ${[t_i, t_{i+1})}_{i=0}^{k-1}$, with the colour assumed constant within each interval, then Equation~\ref{eq:volume_rendering} can be rewritten as
\begin{equation}
\begin{gathered}
C(\mathbf{r}) =\sum_{i=0}^{k-1} w_i\,c(t_i, \mathbf{d}), 
\\
\text{where } \quad 
w_i = \int_{t_i}^{t_{i+1}} T(t)\,\sigma(\mathbf{r}(t))\,dt .
\end{gathered}
\end{equation}

Here, $w_i$ expresses the contribution of the colour of the $i$th interval to the final rendering. We can further simplify $w_i$ as
\begin{equation}
\begin{gathered}
w_i = \int_{t_n}^{t_{i+1}} T(t)\,\sigma(\mathbf{r}(t))\,dt - \int_{t_n}^{t_{i}} T(t)\,\sigma(\mathbf{r}(t))\,dt 
\\
= T(t_i) - T(t_{i+1}) .
\end{gathered}
\end{equation}

Therefore, only samples from intervals in which the transmittance differs between the start and end points contribute to the final ray colour. Intuitively, this implies that samples should be placed in regions where transmittance varies—which is exactly where the ray intersects a surface.

\subsection{Transmittance-based rendering}
\label{sec:transmittance-based rendering}
Given the continuous function $T(t)$ that outputs the transmittance along the ray at point $t$, we aim to identify the specific intervals that contribute meaningfully to the final ray colour—which are intervals where the transmittance exhibits a non-negligible change along the ray path. We then leverage these identified contributing intervals to guide the sampling process, thereby avoiding redundant computations in non-contributing empty or occluded regions. 

Formally, we aim to find the intervals that satisfy the condition
\begin{equation}
\begin{gathered}
T(t_i) - T(t_{i+1}) > \varepsilon ,
\end{gathered}
\end{equation}
where $ \varepsilon$ is a predefined threshold. It is difficult to obtain a closed-form solution for this objective when $T(t)$ is represented by a neural field. Instead, we sample $T(t)$ to reconstruct the transmittance along the ray and identify the contributing intervals, while aiming to achieve this with as few samples as possible. 

To achieve a similar goal of guiding the sampling, most NeRF-based methods rely on Hierarchical Volume Sampling. In this approach, points are first sampled uniformly to construct an estimated probability density function (PDF) of the contribution weights along the ray, which is then used for inverse transform sampling. Conceptually, this is equivalent to sampling $T(t)$ uniformly along the ray and subtracting consecutive evaluations to obtain the weights.

We adopt a more efficient sampling strategy of $T(t)$ to identify contributing intervals by exploiting both the mathematical properties of the function $T(t)$ and the physical properties of a typical scene. In particular, since the volume density is assumed to be non-negative, $T(t)$ is a monotonically decreasing function. Furthermore, transmittance drops only at a single or at a few intervals, where the ray intersects a surface that absorbs light. With these in mind, we introduce a non-uniform sampling algorithm.

\begin{figure}[t]
	\centering
	\includegraphics[width=\linewidth]{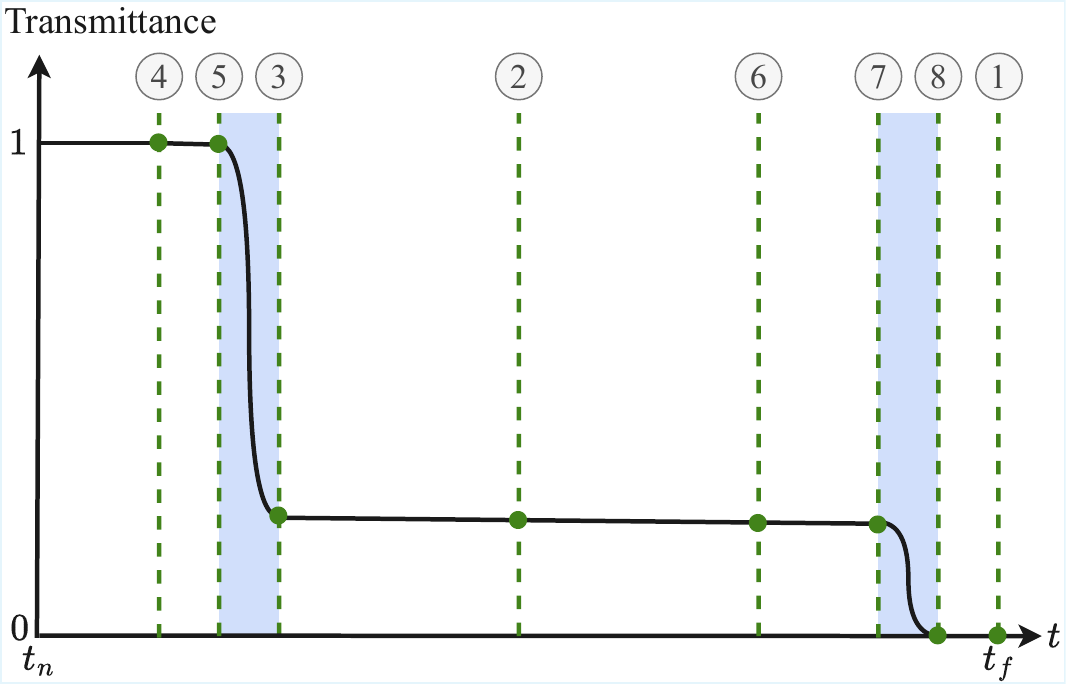
	}
	\caption{
		Bisecting interval refinement. Green circles indicate sample locations, with circled numbers denoting the sampling sequence. At each step, transmittance is evaluated at interval endpoints to decide whether an interval should be refined or skipped. Intervals selected for refinement are recursively subdivided into two equal parts until the maximum refinement depth is reached. The blue regions show the final contributing intervals.
	}
	\label{fig:tbr}
\end{figure}

Instead of placing samples uniformly along the ray, we progressively subdivide the domain of $T(t)$ using a binary search–like strategy. As illustrated in Figure~\ref{fig:tbr}, our algorithm begins with the entire ray interval $[t_n, t_f]$. At each step, we evaluate the transmittance at the endpoints of an interval. If the variation in transmittance across the interval is greater than the threshold $\varepsilon$, and the maximum refinement depth has not yet been reached, the interval is subdivided into two equal subintervals; otherwise, it is skipped. This process is applied recursively until all intervals are either skipped or their refinement depth limit is reached. This strategy  skips large stretches of empty and occluded space where $T(t)$ is essentially constant while quickly refining areas contributing most to the final colour. 

We set the refinement depth such that the final intervals are small enough for the constant colour assumption to hold. The output of this procedure is a partition of the ray into intervals of non-uniform length, each associated with a weight given by the difference in transmittance between its endpoints. When this procedure is used to render colour directly, we take a single colour sample within each contributing interval and compute the final ray colour as the weighted sum of these samples, using the interval weights defined above. These same weights can also be used to construct a piecewise-constant probability distribution over the ray, when this procedure is instead used to build a proposal distribution for sampling.

However, note that this algorithm poses two challenges: 1) Most NeRF-based models  represent volume density $\sigma(\mathbf{r}(s))$ by a neural or other learnable representation, which means that sampling transmittance $T(t)$ requires hundreds of evaluations to numerically approximate the $\int_{t_n}^{t} \sigma(\mathbf{r}(s))\,ds$. 2) This rendering algorithm is not fully differentiable, making it unsuitable to be used directly when optimising the parameters of a representation to learn the radiance field. We will address these challenges in the following sections.

\begin{figure*}[t]
	\centering
	\includegraphics[width=\linewidth]{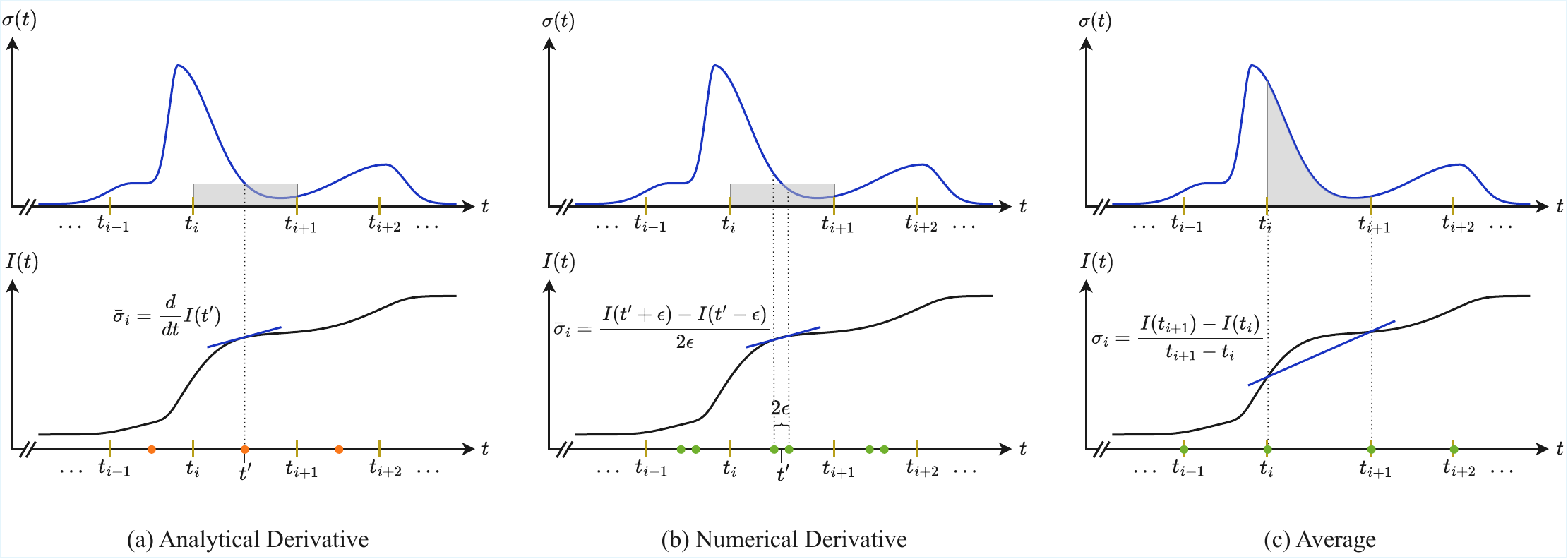}
	
	\caption{
		Different methods to obtain density for optimisation. (a) AutoInt~\cite{lindell2021autoint} computes the derivative of $I(t)$ analytically at a single point within each interval (orange circles) to represent the interval’s density. This requires backpropagation through the gradient during optimisation which is computationally expensive. The grey area shows the resulting estimated integral for the interval ($\bar{\sigma_i} (t_{i+1} - t_i)$). (b) Alternatively, the derivative can be approximated numerically which requires two forward pass (green circles) per interval. Although this is less computationally intensive than the analytical approach during optimisation, it still provides only a point-based estimate. (c) Our work represents the density as its average over each interval which requires nearly one forward pass per interval and yields an accurate estimate of the interval's total density.
	}
	\label{fig:derivative}
\end{figure*}

\subsection{Integration technique}
\label{sec:integeration_trick}
Inspired by AutoInt~\cite{lindell2021autoint}, we let a learnable representation parameterise the integral of the density and train it using a standard NeRF optimisation pipeline, where the volume density is given by the representation’s partial derivatives. With this formulation, sampling transmittance at any point requires only two evaluations.

Formally, we use a learnable representation to approximate the function
\begin{equation}
\begin{gathered}
I(t) = \int_z^t \sigma(\mathbf{r}(s)) \, ds ,
\end{gathered}
\end{equation}
where $z$ is an unknown constant. Then, by the Fundamental Theorem of Calculus, the volume density is obtained as
\begin{equation}
\begin{gathered}
\frac{d}{dt} I(t)
= \frac{d}{dt} \int_{z}^{t} \sigma(\mathbf{r}(s)) \, ds 
= \sigma(\mathbf{r}(t)).
\end{gathered}
\end{equation}

In contrast to AutoInt, which directly optimizes the computational graph obtained by analytically differentiating the representation, we use numerical approximation to obtain the derivative. Note that the derivative of the function $I(t)$ at point $t$ can be approximated using the central difference method as
\begin{equation}
\begin{gathered}
\frac{d}{dt} I(t)
\approx \frac{I(t+\epsilon) - I(t-\epsilon)}{2\,\epsilon},
\end{gathered}
\end{equation}
where $\epsilon$ is a small, positive step size. Although this approach requires two evaluations per point to compute the density, each optimisation step is faster and less memory intensive than when the density is obtained analytically in AutoInt’s framework. Beyond its lower computational cost, it offers several key advantages over the analytical approach. It enables using representations whose analytical derivatives are intractable, or those that are only piecewise differentiable (\eg hybrid and explicit representations). Additionally, this method can be implemented in frameworks that do not support higher-order differentiation (\ie, backpropagation through gradients). Furthermore, it eliminates the need to avoid inputs whose derivative causes instability in the computational graph of the representation's derivative (\eg positional encoding in NeRF). Note that this integration technique can be employed in other applications where obtaining the integral of a signal accurately at low computational cost is of interest.

When training our model, we densely sample the density along each ray. We can evaluate the representation at endpoints of intervals, such that each sample from the representation (except for the first and the last) is used in calculating the density of two adjacent intervals:
\begin{equation}
\begin{gathered}
\bar{\sigma}_i =  \frac{I(t_{i + 1}) - I(t_{i})}{t_{i + 1} - t_{i}} .
\end{gathered}
\end{equation}
Thus, to sample the density of $N$ intervals along a ray, the representation is evaluated $N+1$ times. This further reduces the computational cost, making the training of an integral representation of the density almost the same as training a standard density representation in terms of the number of evaluations required. Moreover, this formulation allows us to represent the density of each interval with the average density across the interval, rather than by the density at a randomly selected point or the midpoint (which is done in most NeRF-based models). As a result, it provides a lower-variance estimation of the volume rendering equation, enabling us to reduce the number of intervals without much difference in the final image quality. Figure~\ref{fig:derivative} provides a visualisation of the difference between the three different approaches to calculate the density.


\subsection{Optimisation}
\label{sec:optimization}

\paragraph{Training vs. inference.} Our transmittance-based rendering algorithm is designed for efficient inference. However, it is not suitable to be directly employed for optimisation since it is not fully differentiable. Therefore, during training, we instead use a conventional NeRF optimisation procedure and obtain density via the numerical differentiation method described in Section~\ref{sec:integeration_trick} whenever required.

\paragraph{Parameterisation.} The integrated density representation takes the 3D position $\mathbf{x} = \mathbf{o} + t \, \mathbf{d}$, together with the viewing direction $\mathbf{d}$ as input, and outputs the integrated density. Note that although density is not view-dependent, the value of its line integral at the point $\mathbf{x}$ is fundamentally path-dependent. To disambiguate between the infinitely many rays that could terminate at $\mathbf{x}$, the input must include the specific direction along which the integration is performed.

\paragraph{Density positivity loss.} Since density is defined as the derivative of the integrated density representation, its values are not necessarily constrained to be positive. Applying a ReLU directly to the derivative output would break the consistency between the integrated density and its derivative. To enforce non-negative densities while preserving this consistency, we introduce a density positivity loss that penalises negative values: 
\begin{equation}
\begin{gathered}
\mathcal{L}_{\text{pos}} = \sum_{i=1}^{N} \max(0,\, -\bar{\sigma}_i)^2 . 
\end{gathered}
\end{equation}
This term acts as a regulariser and is added to the task-specific loss during training.

\section{Experiments}

\begin{table}[!t]
	\centering
	\caption{Quantitative results of our method compared to NeRF, evaluated on the Realistic Synthetic $360^{\circ}$ dataset \cite{mildenhall2020nerf}. Rendering time is the average time per image.}
	\renewcommand{\arraystretch}{1.05}
	\resizebox{\linewidth}{!}{
		\begin{tabular}{l|ccccc}
			\toprule
			Method & $N_{\sigma}\downarrow$ & $N_c\downarrow$ & PSNR$\uparrow$ & Render Time (s)$\downarrow$ & \# Params \\
			\hline
			
			NeRF
			& 256 & 192 & 31.01 & 46.704 & 1,191K \\
			NeRF (Fewer Samples)
			& 32 & 24 & 24.80 & 6.972 & 1,191K \\
			TraNeRF (Ours)
			& 19.29 & 8.78 & 27.16 & 4.679 & 688K \\
			
			\bottomrule
		\end{tabular}
	}
	\label{tab:quantitative}
\end{table}

\begin{table}[!t]
	\centering
	\caption{Comparison of different integration strategies on the \textit{Lego} scene of the Realistic Synthetic $360^{\circ}$ dataset \cite{mildenhall2020nerf}.}
	\setlength{\tabcolsep}{3pt}
	\renewcommand{\arraystretch}{1.05}
	\resizebox{\linewidth}{!}{
		\begin{tabular}{l|ccccc|c}
			\toprule
			& \multicolumn{5}{c|}{Training} & \multicolumn{1}{c}{Inference} \\
			Method & $N$ & $N_{\sigma}$ & $N_c$ & Time (h)$\downarrow$ & Mem. (GB)$\downarrow$ & PSNR$\uparrow$ \\
			\hline
			
			Analytical (AutoInt)
			& 128 & 128 & 128 & 20 & 9.5
			& 25.11 \\
			
			Point Derivative
			& 128 & 256 & 128 & 18 & 9.3
			& 25.27 \\
			
			Interval Averaged (Ours)
			& 128 & 129 & 128 & 13 & 5.0
			& 25.34 \\
			
			\bottomrule
		\end{tabular}
	}
	\label{tab:integration_comparison}
\end{table}

We evaluate our integral-based representation in two settings. We first test our method's ability to learn a scene directly as the primary scene representation for novel-view synthesis (Sec.~\ref{sec:exp-poc}). We then present our main experiment, in which our representation is instead used as a proposal representation within a standard proposal-sampling pipeline, replacing the density-predicting proposal representations used by prior work (Sec.~\ref{sec:exp-proposal}). All experiments were run on a single NVIDIA T4 GPU. Please refer to the Appendix for implementation details.

\begin{figure}[t]
	\centering
	\includegraphics[width=\linewidth]{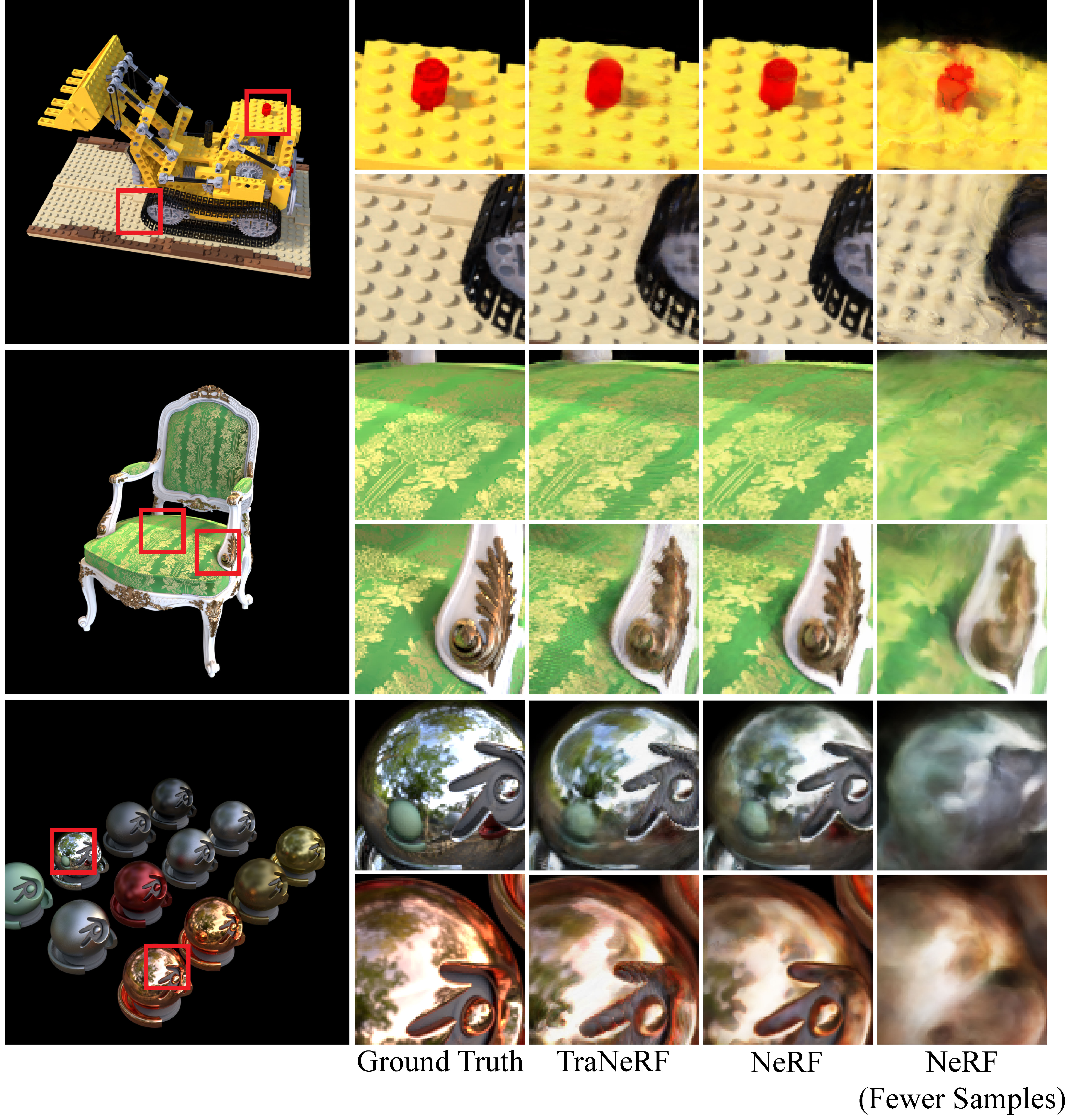}
	
	\caption{
		Qualitative comparisons on the Realistic Synthetic $360^\circ$ \cite{mildenhall2020nerf} dataset.
	}
	\label{fig:qualitative}
\end{figure}

\subsection{Direct scene fitting}
\label{sec:exp-poc}

We first evaluate our integral-based representation as a standalone, primary scene representation, trained end-to-end for novel-view synthesis, as described in Sec.~\ref{sec:optimization}. This setting isolates the behaviour of our integration technique (Sec.~\ref{sec:integeration_trick}) and our transmittance-based rendering algorithm (Sec.~\ref{sec:transmittance-based rendering}) without the additional complexity of a downstream sampling pipeline. We evaluate on the Realistic Synthetic $360^{\circ}$ dataset~\cite{mildenhall2020nerf}, rendering novel views using our transmittance-based rendering algorithm and measuring image quality with PSNR. For this experiment, we use an MLP as the representation, matching the architecture of vanilla NeRF \cite{mildenhall2020nerf}. We refer to the Appendix for implementation details and an ablation study.

\paragraph{Comparison to NeRF} Table~\ref{tab:quantitative} compares TraNeRF against NeRF in terms of rendering quality, model compactness, and inference cost. $N_{\sigma}$ and $N_c$ denote the average number of evaluations per pixel of the integrated density and colour representations, respectively, during inference. At a similar evaluation budget, our method achieves substantially higher PSNR than NeRF. While full NeRF achieves higher PSNR, it does so at substantially greater computational cost. TraNeRF uses roughly an order of magnitude fewer evaluations and about half as many parameters, since it does not require the auxiliary coarse network.

A qualitative comparison is shown on Figure~\ref{fig:qualitative}. Our method performs significantly better than NeRF when using a similar number of  evaluations. Additionally, we achieve an overall appearance comparable to that of full NeRF, while being slightly worse at capturing very fine structures. We attribute this degradation to the increased difficulty of the underlying learning problem, since the integrated density representation must learn the line integral of density along all possible viewing directions, rather than the density itself at a single point, which is a more challenging task.

\begin{table*}[t]
	\centering
	\caption{Comparison of TraNeRF-Prop against occupancy grid and standard
		density-based proposal sampling, with Instant-NGP and K-Planes as the
		scene representation. Time is the average render time per image. Best results are in bold and second
		best are underlined.}
	\label{tab:comparison}
	\small
	\setlength{\tabcolsep}{3pt}
	\renewcommand{\arraystretch}{1.12}
	\begin{tabular*}{\linewidth}{@{\extracolsep{\fill}}l*{9}{c}@{}}
		\toprule
		& \multicolumn{3}{c}{Occupancy Grid} & \multicolumn{3}{c}{Proposal Sampling} & \multicolumn{3}{c}{TraNeRF-Prop (Ours)} \\
		\cmidrule(lr){2-4}\cmidrule(lr){5-7}\cmidrule(lr){8-10}
		Dataset & Time (s)$\downarrow$ & PSNR$\uparrow$ & LPIPS$\downarrow$ & Time (s)$\downarrow$ & PSNR$\uparrow$ & LPIPS$\downarrow$ & Time (s)$\downarrow$ & PSNR$\uparrow$ & LPIPS$\downarrow$ \\
		\midrule
		\multicolumn{10}{@{}l}{\textit{Instant-NGP}} \\
		\hspace{0.8em}LLFF & 1.603 & 26.10 & 0.226 & \underline{1.463} & \underline{26.49} & \underline{0.210} & \textbf{0.696} & \textbf{26.54} & \textbf{0.208} \\
		\hspace{0.8em}Fieldwork & 1.965 & \textbf{33.81} & 0.135 & \underline{1.451} & 33.67 & \underline{0.128} & \textbf{0.653} & \underline{33.68} & \textbf{0.121} \\
		\hspace{0.8em}Lab & \underline{0.724} & 36.39 & 0.111 & 1.414 & \underline{38.17} & \underline{0.103} & \textbf{0.604} & \textbf{38.80} & \textbf{0.096} \\
		\hspace{0.8em}Mip-NeRF 360 & \underline{0.995} & 26.35 & 0.359 & 1.947 & \textbf{27.61} & \textbf{0.290} & \textbf{0.888} & \underline{26.76} & \underline{0.320} \\
		\midrule
		\multicolumn{10}{@{}l}{\textit{K-Planes}} \\
		\hspace{0.8em}LLFF & \underline{2.160} & 26.44 & 0.219 & 4.845 & \textbf{26.56} & \textbf{0.208} & \textbf{1.787} & \underline{26.49} & \underline{0.212} \\
		\hspace{0.8em}Fieldwork & \underline{1.492} & 32.18 & \underline{0.193} & 4.126 & \underline{32.65} & 0.194 & \textbf{1.339} & \textbf{32.97} & \textbf{0.171} \\
		\hspace{0.8em}Lab & \underline{1.406} & 35.90 & \underline{0.129} & 4.178 & \underline{36.88} & 0.139 & \textbf{1.211} & \textbf{37.27} & \textbf{0.127} \\
		\hspace{0.8em}Technicolor$^{*}$ & \underline{2.273} & \textbf{32.54} & \textbf{0.187} & 3.425 & 29.43 & 0.240 & \textbf{1.287} & \underline{31.63} & \underline{0.206} \\
		\bottomrule
	\end{tabular*}
	
	\vspace{2pt}
	\begin{minipage}{\linewidth}
		\footnotesize
		$^{*}$\, denotes a dynamic-scene dataset.
	\end{minipage}
\end{table*}

\paragraph{Integration strategy} We next isolate the effect of our integration technique (Sec.~\ref{sec:integeration_trick}) by comparing it against the two alternative strategies for obtaining density illustrated in Figure~\ref{fig:derivative}, an analytical approach following AutoInt~\cite{lindell2021autoint}, and a point-based numerical approximation that evaluates the derivative at a single point per interval rather than averaging it across the interval. Table~\ref{tab:integration_comparison} reports training time, memory usage, and rendering quality on the \textit{Lego} scene of the Realistic Synthetic $360^{\circ}$ dataset for all three strategies, with the number of intervals $N$ held fixed. Our interval-averaged formulation matches the rendering quality of both alternatives, while requiring substantially less training time and memory than either approach, one of which must backpropagate through the derivative computation graph, and the other of which requires two representation evaluations per interval.

\begin{figure*}[!t]
	\centering
	\includegraphics[width=\linewidth]{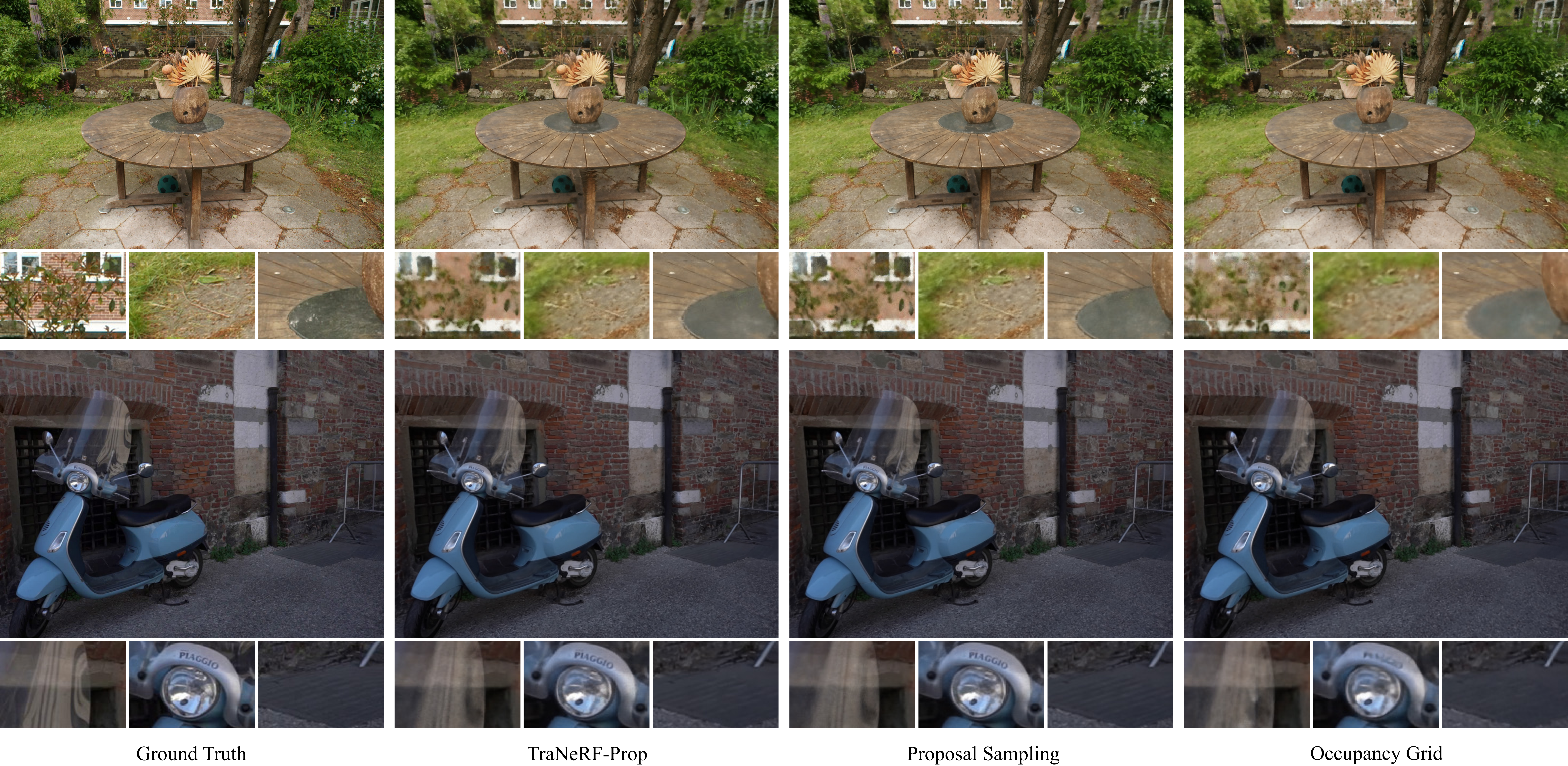}
	
	\caption{Visual quality comparison of different sampling methods. Occupancy grid tends to over-smooth intricate scene geometry, whereas TraNeRF-Prop and standard proposal sampling preserve sharp details, such as thin foliage against window frames and the scooter headlight lettering.
	}
	\label{fig:comp_exp2}
\end{figure*}
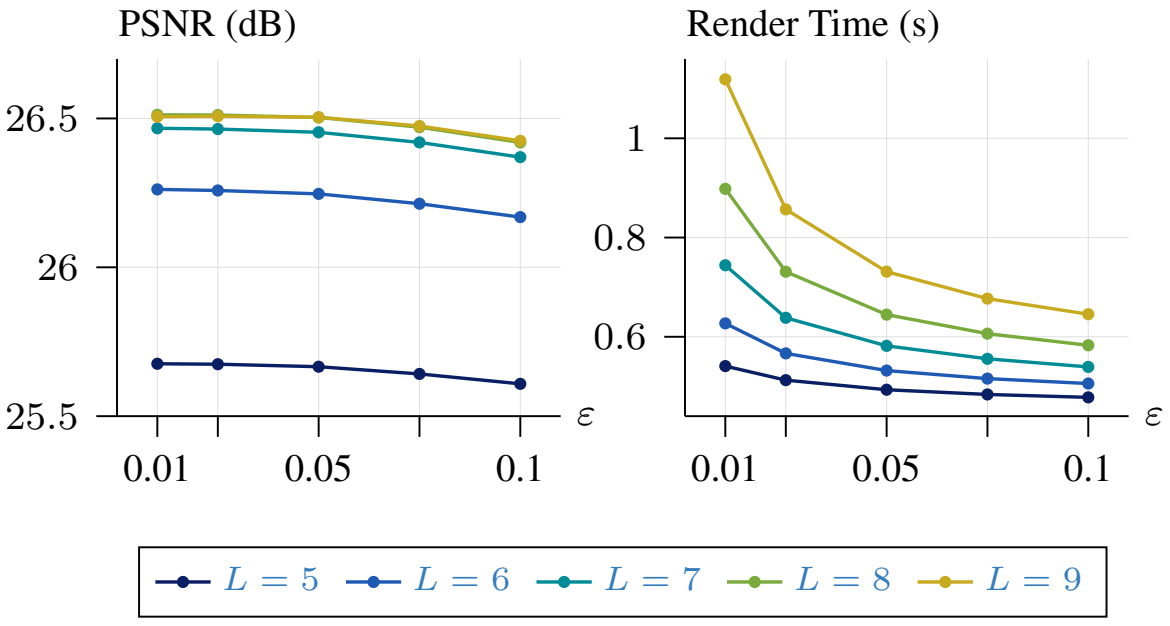
\begin{figure}[t]
	\centering
	\resizebox{\linewidth}{!}{

%


\definecolor{L5}{RGB}{ 10,  30, 100}  
\definecolor{L6}{RGB}{ 30,  90, 180}  
\definecolor{L7}{RGB}{  0, 140, 150}  
\definecolor{L8}{RGB}{120, 170,  60}  
\definecolor{L9}{RGB}{200, 170,  30}  

\pgfplotsset{
	every axis/.append style={
		mark size=0.9pt,
		line width=0.7pt,
		tick align=outside,
		tick style={black, thin},
		axis line style={black, thin},
		label style={font=\footnotesize},
		tick label style={font=\footnotesize},
		title style={font=\small\bfseries, yshift=1pt},
		grid=major,
		grid style={line width=0.2pt, draw=gray!25},
		axis x line*=bottom,
		axis y line*=left,
		clip=false,
	},
	every mark/.append style={mark size=0.9pt, line width=0.8pt},
}

\hspace*{-0.cm}%
\begin{tikzpicture}
	
	\begin{axis}[
		name=plotA,
		width=(\linewidth/2) * 1.15, height=\linewidth/2,
		xlabel={}, ylabel={},
		xmin=0.0, xmax=0.11,
		xtick={0.01,0.025,0.05,0.075,0.1},
		xticklabels={0.01,,0.05,,0.1},
		ymin=25.5, ymax=26.7,
		legend to name={sharedlegend},
		legend columns=5,
		legend style={font=\scriptsize, /tikz/every even column/.append style={column sep=3pt}, legend image post style={mark size=0.9pt, line width=0.7pt}, 
			legend image code/.code={
				\draw[#1, mark=none] (0cm,0cm) -- (0.4cm,0cm);
				\draw[#1] plot coordinates {(0.2cm,0cm)};
		}},
		]
		
		\node[anchor=south west, font=\footnotesize, inner sep=0pt, yshift=3pt] at (rel axis cs:0,1) {PSNR (dB)};
		\node[anchor=west, font=\footnotesize, inner sep=0pt, xshift=3pt] at (rel axis cs:1,0) {$\varepsilon$};
		
		\addplot[color=L5, mark=*] coordinates {
			(0.01,25.675990734213876) (0.025,25.674508760088965) (0.05,25.666085859707422)
			(0.075,25.641830800260813) (0.1,25.608598883379074)
		};
		\addlegendentry{$L=5$}
		
		\addplot[color=L6, mark=*] coordinates {
			(0.01,26.26172448765664) (0.025,26.258039804867337) (0.05,26.246661015067783)
			(0.075,26.21358388917787) (0.1,26.16866584363438)
		};
		\addlegendentry{$L=6$}
		
		\addplot[color=L7, mark=*] coordinates {
			(0.01,26.467078780560268) (0.025,26.464354692186628) (0.05,26.453501472586677)
			(0.075,26.419536492938086) (0.1,26.37004719376564)
		};
		\addlegendentry{$L=7$}
		
		\addplot[color=L8, mark=*] coordinates {
			(0.01,26.512198630117233) (0.025,26.511439116795856) (0.05,26.503373626584096)
			(0.075,26.470704765263058) (0.1,26.419403131235214)
		};
		\addlegendentry{$L=8$}
		
		\addplot[color=L9, mark=*] coordinates {
			(0.01,26.505846052510396) (0.025,26.507345059088294) (0.05,26.504088230076288)
			(0.075,26.4746562233993) (0.1,26.424858571518037)
		};
		\addlegendentry{$L=9$}
		
	\end{axis}
	
	\begin{axis}[
		at={($(plotA.south east)+(0.9cm,0)$)},
		anchor=south west,
		name=plotB,
		width=(\linewidth/2) * 1.15, height=\linewidth/2,
		xlabel={}, ylabel={},
		xmin=0.0, xmax=0.11,
		xtick={0.01,0.025,0.05,0.075,0.1},
		xticklabels={0.01,,0.05,,0.1},
		ymin=0.44, ymax=1.16,
		]
		
		\node[anchor=south west, font=\footnotesize, inner sep=0pt, yshift=3pt] at (rel axis cs:0,1) {Render Time (s)};
		\node[anchor=west, font=\footnotesize, inner sep=0pt, xshift=3pt] at (rel axis cs:1,0) {$\varepsilon$};
		
		\addplot[color=L5, mark=*] coordinates {
			(0.01,0.5409012552018989) (0.025,0.5125773079814053) (0.05,0.4932760851520125)
			(0.075,0.48376375069175) (0.1,0.47788718031758554)
		};
		
		\addplot[color=L6, mark=*] coordinates {
			(0.01,0.6270331951416749) (0.025,0.5665495050673497) (0.05,0.531895465330764)
			(0.075,0.5156818700434829) (0.1,0.5057689557586129)
		};
		
		\addplot[color=L7, mark=*] coordinates {
			(0.01,0.7441194407002025) (0.025,0.638250918900338) (0.05,0.5817139355435161)
			(0.075,0.5555907457480822) (0.1,0.5392892740698343)
		};
		
		\addplot[color=L8, mark=*] coordinates {
			(0.01,0.8982194079336491) (0.025,0.73115784748369) (0.05,0.6446426148062889)
			(0.075,0.6062761564513427) (0.1,0.5828560173105664)
		};
		
		\addplot[color=L9, mark=*] coordinates {
			(0.01,1.1188897970482554) (0.025,0.8568128753418042) (0.05,0.7312405604509581)
			(0.075,0.6769052202363609) (0.1,0.6454714812776751)
		};
		
	\end{axis}
	
	\node[yshift=-1.2cm] at ($(plotA.south)!0.5!(plotB.south)$) {\ref{sharedlegend}};
	
\end{tikzpicture}}
	
	\caption{Average PSNR and average rendering time vs. $\varepsilon$, for different maximum refinement level $L$. The $L=8$ and $L=9$ PSNR curves are nearly identical and largely overlap.}
	\label{fig:psnr_time_vs_epsilon}
\end{figure}

\subsection{Application to proposal sampling}

\label{sec:exp-proposal}

In the previous experiment, we showed that our transmittance-based rendering algorithm significantly accelerates rendering, though it struggles to capture very fine detail in some regions of the scene. While this can lead to lower quality when our representation is used directly to model scene appearance, we find that it is sufficient for estimating scene geometry, which is all that is required of a proposal representation. Adapting an existing proposal-sampling pipeline to use our representation requires only a few lines of code change to the training loop, along with a different sampling algorithm at inference.

Concretely, the main scene representation is trained as usual, while the proposal representation is trained jointly using the standard histogram loss, but parameterised to output the integral of density rather than density itself. At inference, We use our bisecting interval refinement to partition each ray into intervals and compute the corresponding interval weights, which are used to construct the proposal distribution for sampling the main scene representation. The result is fewer proposal evaluations per ray for a similar sampling accuracy.

We evaluate this setting, which we refer to as \emph{TraNeRF-Prop}, with two backbone representations, Instant-NGP~\cite{mueller2022instant} and K-Planes~\cite{kplanes_2023}, used both as the main scene representation and as the underlying architecture of the proposal representation. We compare against two of the most widely-used efficient sampling methods, an occupancy grid sampler~\cite{mueller2022instant, li2023nerfacc} and a standard density-based proposal representation~\cite{barron2022mip360, li2023nerfacc}. The latter is trained with the same histogram loss, but predicts density directly rather than its integral. We evaluate on four real-world static datasets, LLFF~\cite{mildenhall2019llff}, Mip-NeRF 360~\cite{barron2022mip360}, Fieldwork~\cite{liang2024perceptual}, and Lab~\cite{liang2024perceptual} datasets, as well as one dynamic dataset, Technicolor~\cite{sabater2017dataset}. Table~\ref{tab:comparison} reports render time, PSNR, and LPIPS across all datasets and backbones.

\paragraph{Static scenes.} Table~\ref{tab:comparison} shows that TraNeRF-Prop
achieves the lowest render time on every dataset and backbone combination.
Relative to standard proposal sampling, it reduces render time by more than
half in all cases, and by up to $3.5\times$ on K-Planes, where the proposal
representation is more costly to evaluate. Relative to the occupancy grid, the
speed-up is more modest, ranging from $3\times$ to $1.1\times$.

In terms of quality, TraNeRF-Prop is on par with or better than standard
proposal sampling on all datasets except Mip-NeRF 360, where it is lower. On this
dataset it nevertheless outperforms the occupancy grid in both PSNR and LPIPS.
We attribute the gap to proposal sampling on Mip-NeRF 360 to the integrated
density being path-dependent (Sec.~\ref{sec:optimization}), while hybrid
representations such as Instant-NGP and K-Planes allocate limited capacity to
directional input, which makes the integrated density harder to represent with
them in $360^\circ$ scenes.

Figure~\ref{fig:comp_exp2} shows qualitative comparisons across the evaluated
sampling methods. We observe that, compared to TraNeRF-Prop and standard
proposal sampling, the occupancy grid tends to over-smooth fine details, as
illustrated by the examples in the figure. We attribute this to the predefined
marching step sizes of the occupancy grid, which lack the ray-adaptive
resolution needed to localise thin and complex geometry. This smoothing is not always well reflected in image quality metrics, especially PSNR~\cite{liang2024perceptual}.

\paragraph{Dynamic scenes.}
We evaluate dynamic content on the Technicolor dataset~\cite{sabater2017dataset},
whose scenes contain substantial motion. Rather than the short 50-frame clips
often used for this dataset~\cite{attal2023hyperreel}, we use 300 frames
(10 seconds at 30\,fps) of each scene, so that training and evaluation cover
a long span of motion. As shown in Table~\ref{tab:comparison}, TraNeRF-Prop
achieves the lowest render time, being $1.8\times$ faster than the occupancy
grid and $2.7\times$ faster than standard proposal sampling. Occupancy grids
are inherently less efficient in dynamic scenes when, as is common, a single
grid is shared across all timesteps and stores the union of the occupancy over
time~\cite{li2023nerfacc}, which limits how much empty space can be skipped.

In terms of quality, TraNeRF-Prop achieves higher PSNR and lower LPIPS than
standard proposal sampling, although the occupancy grid scores higher than both.
This contrasts with the static datasets using the same K-Planes backbone, where
TraNeRF-Prop outperforms the occupancy grid. In the rendered videos, we observe that both proposal-based methods have difficulty reproducing fast motion. We
hypothesise that this is partly related to the underlying representation, as
factorised plane-based representations with a temporal smoothness prior can
struggle to capture fast and complex motion~\cite{azzarelli2023waveplanes}.
This is consistent with reported difficulties of K-Planes on highly dynamic
scenes~\cite{li2024comparative}. Since proposal-based methods rely on a
time-varying proposal representation in addition to the main one, this
limitation affects them twice, whereas the occupancy grid requires no separate
time-varying proposal model. A representation with stronger temporal modelling
may therefore narrow or close this quality gap.

\begin{figure*}[t]
	\centering
	\includegraphics[width=\linewidth]{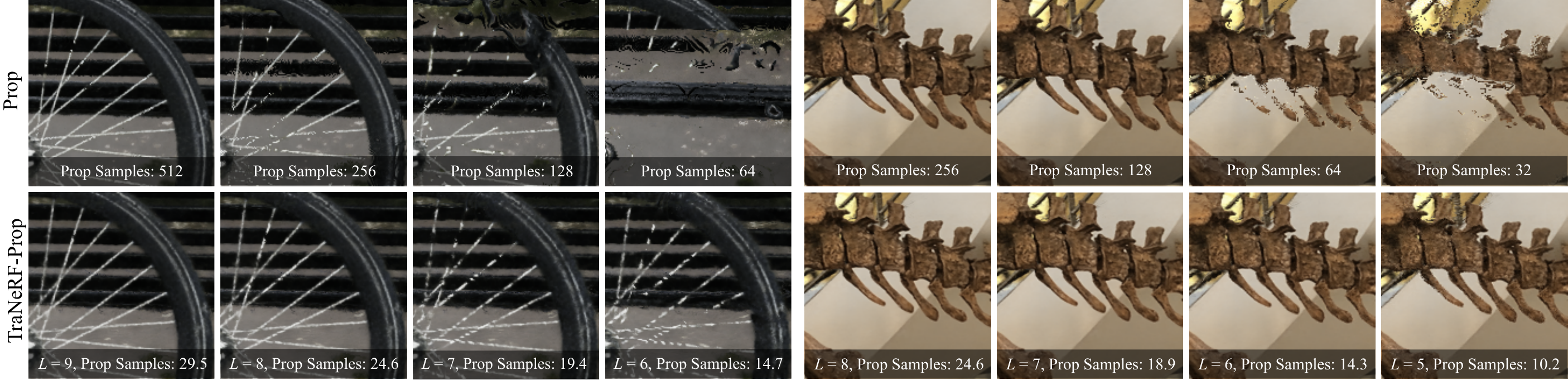}
	
	\caption{
		Robustness to undersampling. As proposal sampling resolution decreases (left to right), thin structures disappear under a standard density-based proposal representation (\textit{top}), while our proposal representation (\textit{bottom}) better preserves them, even at substantially lower sampling resolutions.
	}
	\label{fig:undersampling}
	\label{fig:undersamplingl}
\end{figure*}

\paragraph{Refinement parameters} Figure~\ref{fig:psnr_time_vs_epsilon} examines the sensitivity of our method to two parameters of our bisecting interval refinement on the LLFF dataset, the refinement threshold $\varepsilon$ and the maximum refinement depth $L$, which bounds the finest interval partition to a resolution of $2^L$ intervals along the ray. As expected, decreasing $\varepsilon$ increases render time by allowing fewer intervals to be skipped, while increasing PSNR up to a saturation point. Increasing $L$ has a similar effect, since it raises the resolution at which the search can still refine. Beyond a moderate depth, however, further increases in $L$ yield diminishing improvements in PSNR while continuing to increase render time, indicating that most of the achievable gain is captured well before the maximum depth. We set $\varepsilon = 0.05$ and $L = 8$ in all experiments unless stated otherwise.

\paragraph{Robustness to undersampling} A further advantage of our method is its robustness to low sampling resolutions. Since a density-based proposal representation is queried only at discrete sample locations, a thin structure that falls between two consecutive samples contributes nothing to the resulting weights and might therefore be missed when rendering the scene. In contrast, our proposal representation evaluates the integral of density directly at each interval's endpoints, capturing any density contained within an interval by construction, independent of the interval's width. Figure~\ref{fig:undersampling} illustrates this effect at progressively lower sampling resolutions. As the number of samples decreases, thin structures such as bicycle spokes gradually disappear with the density-based proposal representation, whereas our approach preserves most of these structures and degrades much more gracefully.

	\section{Conclusion}
We have presented TraNeRF, a novel approach to accelerating radiance field rendering that exploits the structure of the transmittance function to efficiently localise contributing intervals along each ray, paired with an efficient integrated density representation that reduces transmittance evaluation to only two representation queries per interval. We demonstrated this approach both as a standalone scene representation, and as a drop-in proposal representation within existing proposal-sampling pipelines. In the latter setting, which we identify as the more practically relevant application, TraNeRF consistently reduces rendering time relative to both occupancy grid sampling and standard density-based proposal sampling across a range of static and dynamic scenes and backbone representations, while achieving comparable or better rendering quality in most cases, and providing greater robustness to undersampling. Used directly as a standalone representation, TraNeRF achieves substantial acceleration and a reduction in parameter count by half relative to NeRF, at some cost in image quality. We hope this work motivates further exploration of transmittance-based formulations for fast neural rendering.

\paragraph{Limitations and future work}
Our method might occasionally exhibit some view-dependent artefacts, particularly when used as a standalone representation in the $360^\circ$ setup. This primarily arises because the current parameterisation does not enforce density to be view-independent, and more rarely because $\mathcal{L}_{\text{pos}}$ fails to maintain positive density values in small regions. Future research could focus on addressing these issues. As discussed in Sec.~\ref{sec:exp-proposal}, we similarly observe some degradation in rendering quality when the method is used as the proposal representation in the $360^\circ$ setup. We attribute this to the limited capacity that current hybrid representations allocate to directional inputs, which is a limitation of the underlying representation rather than of our method itself. We emphasise that learning the integral of density is inherently different from learning the density itself, and thus exploring alternative architectures and representations may be a promising direction. Finally, we believe our transmittance-based rendering will be of interest in scenarios where rendering inherently requires a large number of samples. This includes large-scale settings \cite{martinbrualla2020nerfw, Turki_2022_CVPR}, where up to 2048 samples per ray are used, for which our approach requires only a logarithmic fraction of that sample count, as well as applications such as neural reflectance fields \cite{Bi2020NeuralRF}, where transmittance from light sources must also be evaluated.
	\FloatBarrier

	{\small
		\bibliographystyle{ieeenat_fullname}
		\bibliography{main}
	}

	\appendix
	\ifdefined\CGFSuppOnly\else\clearpage\fi

\begin{figure*}[t]
	\centering
	\includegraphics[width=\linewidth]{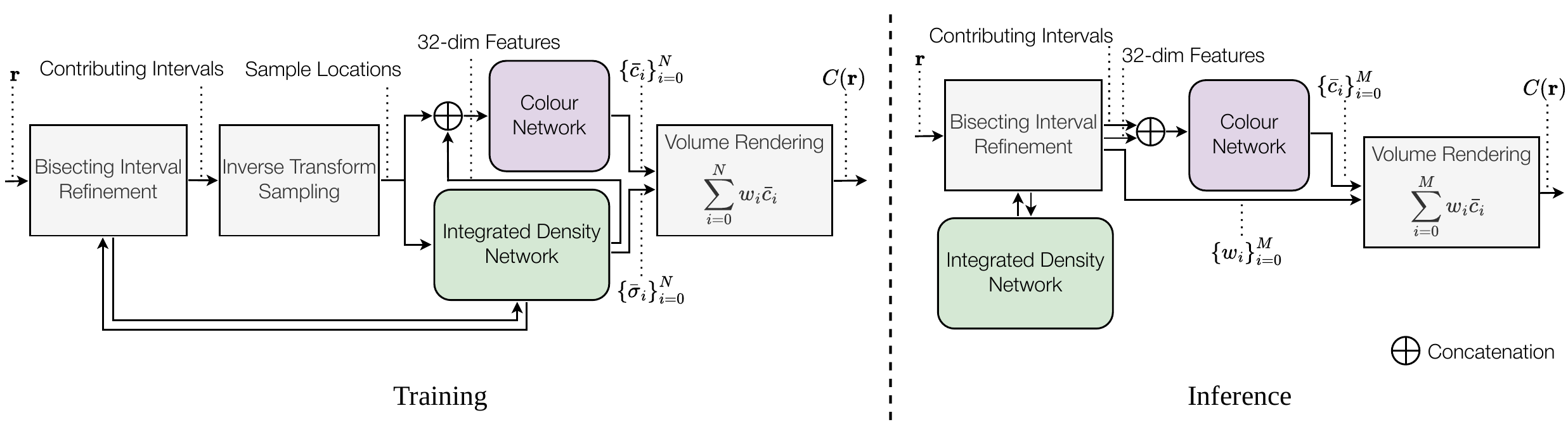}
	
	\caption{
		Training and inference pipeline. During training, the bisecting interval refinement is used only to estimate the PDF of weights along rays. At inference, our transmittance-based rendering directly uses the output of the bisecting interval refinement to sample the colour representation and render the rays. $M$ is the number of contributing intervals of ray $\mathbf{r}$ at inference.
	}
	\label{fig:pipeline}
\end{figure*}
\section{Additional implementation details for direct scene fitting}
\label{sec:appendix-poc}

This section provides implementation details for the direct scene fitting experiment presented in Sec.~\ref{sec:exp-poc}. The training and inference pipeline is overviewed in Figure~\ref{fig:pipeline}.

\paragraph{Network architecture.} Our integrated density representation is an 8-layer MLP with 256 hidden units and Swish~\cite{ramachandran2017searching} activations. In addition to the integrated density described in Sec.~\ref{sec:optimization}, it also outputs a 32-dimensional integrated feature vector. The colour representation is a separate 3-layer MLP of the same hidden unit size with ReLU activations. It takes as input the expected value of the encoded 3D position $\mathbf{x}$ and the integrated feature vector over an interval, along with the viewing direction $\mathbf{d}$, and outputs the RGB colour.

\paragraph{Loss function.} We minimise the following total loss:
\begin{equation}
	\mathcal{L}_{\text{total}} = \mathcal{L}_{\text{recon}} + \lambda_{\text{pos}} \, \mathcal{L}_{\text{pos}} + \lambda_{\text{dist}} \, \mathcal{L}_{\text{dist}},
\end{equation}
averaged over all rays in each batch, where $\mathcal{L}_{\text{recon}}$ is the photometric reconstruction loss and $\mathcal{L}_{\text{pos}}$ is the density positivity loss introduced in Sec.~\ref{sec:optimization}. We additionally employ the distortion loss $\mathcal{L}_{\text{dist}}$~\cite{barron2022mip}, which mitigates artefacts such as ``floaters'' and ``background collapse'' by encouraging a compact distribution of weights along each ray. We find this loss particularly useful for accelerating our transmittance-based rendering algorithm (Sec.~\ref{sec:transmittance-based rendering}), as it significantly reduces the number of contributing intervals identified along each ray. We use the implementation by Sun~\etal~\cite{sun2022improved}, where the computation is $\mathcal{O}(N)$. We set $\lambda_{\text{pos}} = 0.1$ and $\lambda_{\text{dist}} = 0.01$ in our experiment.

We apply linear scheduling to both loss weights during training. $\lambda_{\text{pos}}$ is linearly increased from $0$ to $0.1$ over the first $7\text{k}$ iterations. Starting from the $8\text{k}$-th iteration, $\lambda_{\text{dist}}$ is then linearly increased from $0$ to $0.01$ over the following $7\text{k}$ iterations. We observe that ramping up both terms simultaneously results in a degraded solution.

\paragraph{Guided sampling during training.} To allocate training samples proportionally to their expected effect on the final rendering, we construct the PDF of weights along the ray using the same bisecting interval refinement described in Sec.~\ref{sec:transmittance-based rendering}. We then use inverse transform sampling to draw $\frac{N}{2}+1$ points from this distribution. These samples, together with $\frac{N}{2}$ additional points obtained via stratified uniform sampling, define the endpoints of the $N$ intervals used during training.

\paragraph{Fine-tuning.} Since the rendering procedure used during training differs from the transmittance-based rendering used at inference, the representation's parameters may become specialised to the training-time approximation, which can lead to slight discrepancies in the rendered results at inference. To address this, we perform a brief fine-tuning phase in which only the colour representation is optimised using our transmittance-based rendering algorithm, while the integrated density representation is kept frozen. Because the colour representation contains relatively few parameters, we substantially increase the batch size during this phase.

\paragraph{Optimisation hyperparameters.} We optimise using Adam~\cite{2015-kingma} for $300\text{k}$ iterations with a batch size of $2^{12}$ rays, each sampled at $N = 128$ intervals, and a learning rate annealed logarithmically from $5 \times 10^{-4}$ to $5 \times 10^{-5}$. During the fine-tuning phase, we run an additional $5\text{k}$ iterations of Adam with a batch size of $2^{17}$, and a learning rate annealed logarithmically from $2 \times 10^{-4}$ to $10^{-4}$.

\begin{table}[t]
	\centering
	\caption{Ablation results of our model on the \textit{Lego} scene from the Realistic Synthetic $360^\circ$~\cite{mildenhall2020nerf} dataset. Note that all variants in this ablation are trained for $300\text{k}$ iterations with a batch size of $4096$ rays, which differs from the $100\text{k}$ iterations and batch size of $1024$ rays used to obtain Table~\ref{tab:integration_comparison} in the main paper.}
	\setlength{\tabcolsep}{8pt}
	\renewcommand{\arraystretch}{1.05}
	\resizebox{\linewidth}{!}{
		\begin{tabular}{l|ccc|ccc}
			\toprule
			& \multicolumn{3}{c|}{Training} & \multicolumn{3}{c}{Inference} \\
			Method  & $N$ & $N_{\sigma}$ & $N_c$ & $N_{\sigma}$ & $N_c$ & PSNR$\uparrow$ \\
			\hline
			
			No $\mathcal{L}_{\text{dist}}$ & 128 & 129 & 128 & 53.53 & 33.13 & 26.82 \\
			
			More Intervals & 256 & 257 & 256 & 22.10 & 10.90 & 26.47 \\
			
			No Fine-Tuning & 128 & 129 & 128 & 21.16 & 10.31 & 26.40 \\
			
			Complete Model & 128 & 129 & 128 & 21.16 & 10.31 & 26.57 \\
			\bottomrule
			
		\end{tabular}
	}\label{tab:abblations}
\end{table}

\paragraph{Ablation study.} Table~\ref{tab:abblations} reports the effect of removing individual components from our full training pipeline. Removing the distortion loss (``No $\mathcal{L}_{\text{dist}}$'') substantially increases the number of contributing intervals evaluated at inference. Increasing the number of training intervals from $128$ to $256$ (``More Intervals'') does not improve PSNR, indicating that our interval-averaged formulation already provides a sufficiently accurate training signal at $N=128$. Finally, removing the fine-tuning stage (``No Fine-Tuning'') reduces PSNR relative to our complete model, confirming the benefit of this stage.

\section{Additional implementation details for proposal sampling}
\label{sec:appendix-proposal}
This section provides implementation details for the proposal sampling experiment presented in Sec.~\ref{sec:exp-proposal}. Our implementation is built on nerfacc~\cite{li2023nerfacc}, which we also use to obtain both the occupancy grid and standard proposal sampling baselines reported in Table~\ref{tab:comparison}.

\paragraph{Training.} The proposal representation is optimised using the standard histogram loss between its predicted CDF and that of the main scene representation, together with our density positivity loss (Sec.~\ref{sec:optimization}), weighted by $0.01$ relative to the histogram loss. For K-Planes, we additionally use the same regularisation terms as in their original implementation. Across all datasets, we use a similar number of proposal samples for both standard proposal sampling and our TraNeRF proposal sampling during training. Both the main scene representation and the proposal representation are optimised with Adam, using a linear warm-up over the first $100$ iterations followed by a multi-step decay at $50\%$, $75\%$, and $90\%$ of training. We train static scenes for $20\text{k}$ iterations and dynamic scenes for $40\text{k}$ iterations, with a batch size of $4{,}096$ rays, and optimise the main scene representation using a smooth $L_1$ photometric loss.

\paragraph{Importance sampling by temporal difference.} For dynamic scenes, we additionally bias ray sampling towards regions of temporal change, following the strategy introduced by DyNeRF~\cite{li2022neural} and adopted in our implementation following K-Planes~\cite{kplanes_2023}. During the final portion of training, we increase the sampling probability of rays whose colour changes most across nearby frames, which concentrates training on dynamic regions of the scene rather than sampling all rays uniformly.

\paragraph{Datasets and evaluation.} For static scenes, we train and evaluate at a resolution of $1008 \times 756$ for the LLFF, Lab, and Fieldwork datasets. For dynamic scenes, we train and evaluate on Technicolor at a resolution of
$1024 \times 544$, using $300$ frames per scene and a single held-out view
for evaluation. When using our TraNeRF proposal representation, all datasets are evaluated with a maximum refinement depth of $L=8$ and threshold $\varepsilon=0.05$, with the exception of Mip-NeRF 360, which we evaluate with $L=9$ and $\varepsilon=0.05$.

\begin{table}[t]
	\centering
	\caption{Comparison of TraNeRF used at training against Proposal Network.}
	\label{tab:comparison_training}
	
	\scriptsize
	\setlength{\tabcolsep}{4pt}
	\renewcommand{\arraystretch}{1.05}
	\resizebox{\linewidth}{!}{
		\begin{tabular}{lcccc}
			\toprule
			Method & Render Time$\downarrow$ & PSNR$\uparrow$ & LPIPS$\downarrow$ & Training Time (s)$\downarrow$\\
			\midrule
			
			TraNeRF-Prop (Training \& Inference) & \textbf{0.686} & 26.09 & 0.226 & \textbf{319}\\
			Proposal Sampling & 1.463 & \textbf{26.49} & \textbf{0.210} & 400\\
			
			\bottomrule
		\end{tabular}
	}
\end{table}

\paragraph{Bisecting interval refinement at training.} In our main experiment, our bisecting interval refinement (Sec.~\ref{sec:transmittance-based rendering}) is used only at inference, while training relies on conventional hierarchical sampling (Sec.~\ref{sec:optimization}). We evaluate a variant, denoted \emph{TraNeRF-Prop (Training \& Inference)}, in which the same bisecting interval refinement used at inference is also used to construct the proposal distribution during training, replacing conventional hierarchical sampling entirely. We evaluate this variant on the LLFF dataset with Instant-NGP, reporting results in Table~\ref{tab:comparison_training}. TraNeRF-Prop (Training \& Inference) reduces training time by roughly $20\%$ relative to standard proposal sampling, at a small cost in PSNR. This suggests that our bisecting interval refinement is not limited to accelerating inference, and can also reduce training cost, though further work is needed to close the resulting quality gap.

\enlargethispage{\baselineskip}
\section{Additional results}
\label{sec:additional results}
\begin{figure*}[!tp]
	\centering
	\includegraphics[width=\textwidth,height=0.86\textheight,keepaspectratio]{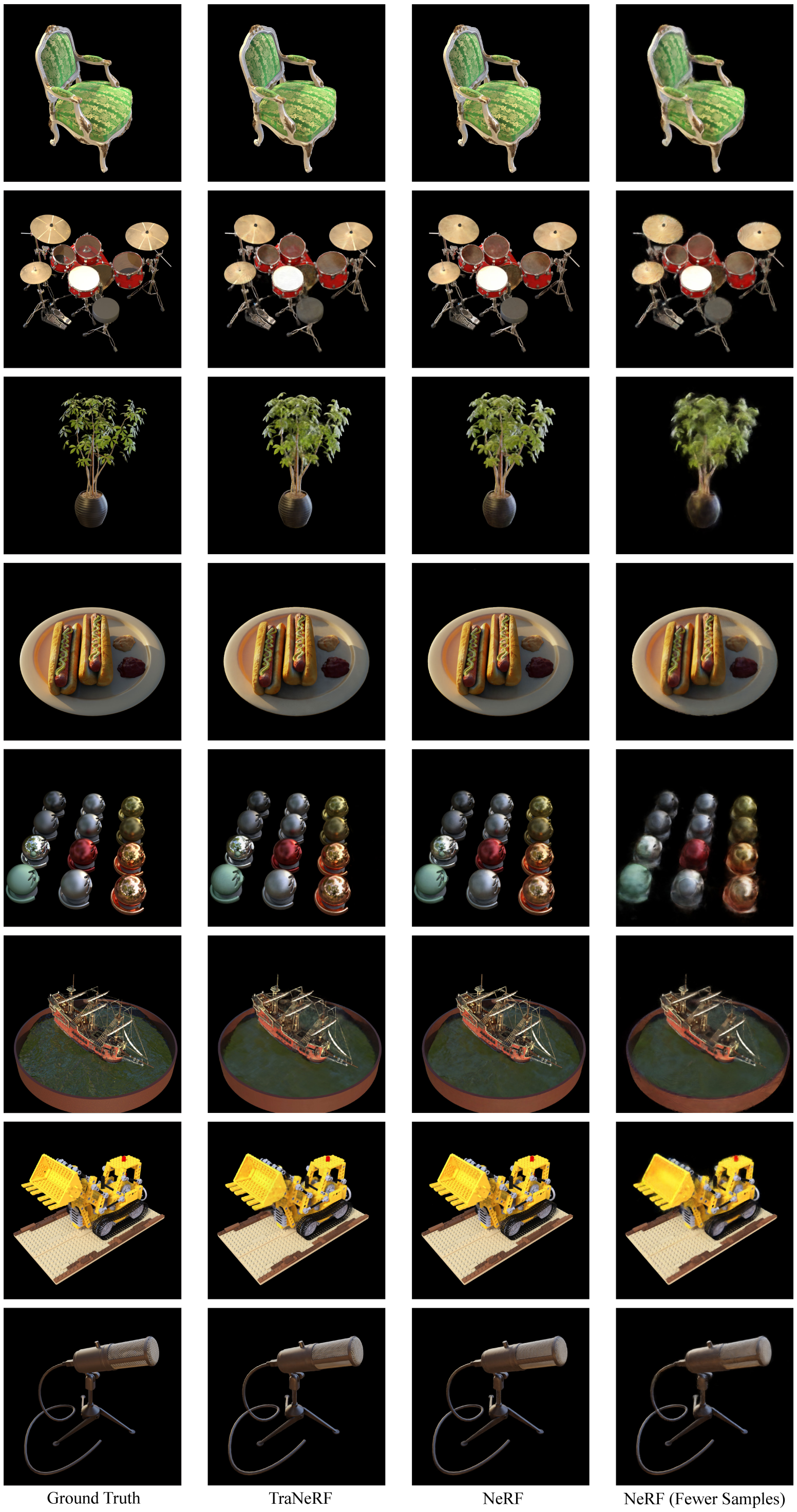}
	
	\caption{
		Supplemental qualitative results on the Realistic Synthetic $360^\circ$ dataset \cite{mildenhall2020nerf}.
	}
	\label{fig:suppl_blender}
\end{figure*}

\begin{figure*}[p]
\centering
	\includegraphics[width=0.70\textwidth]{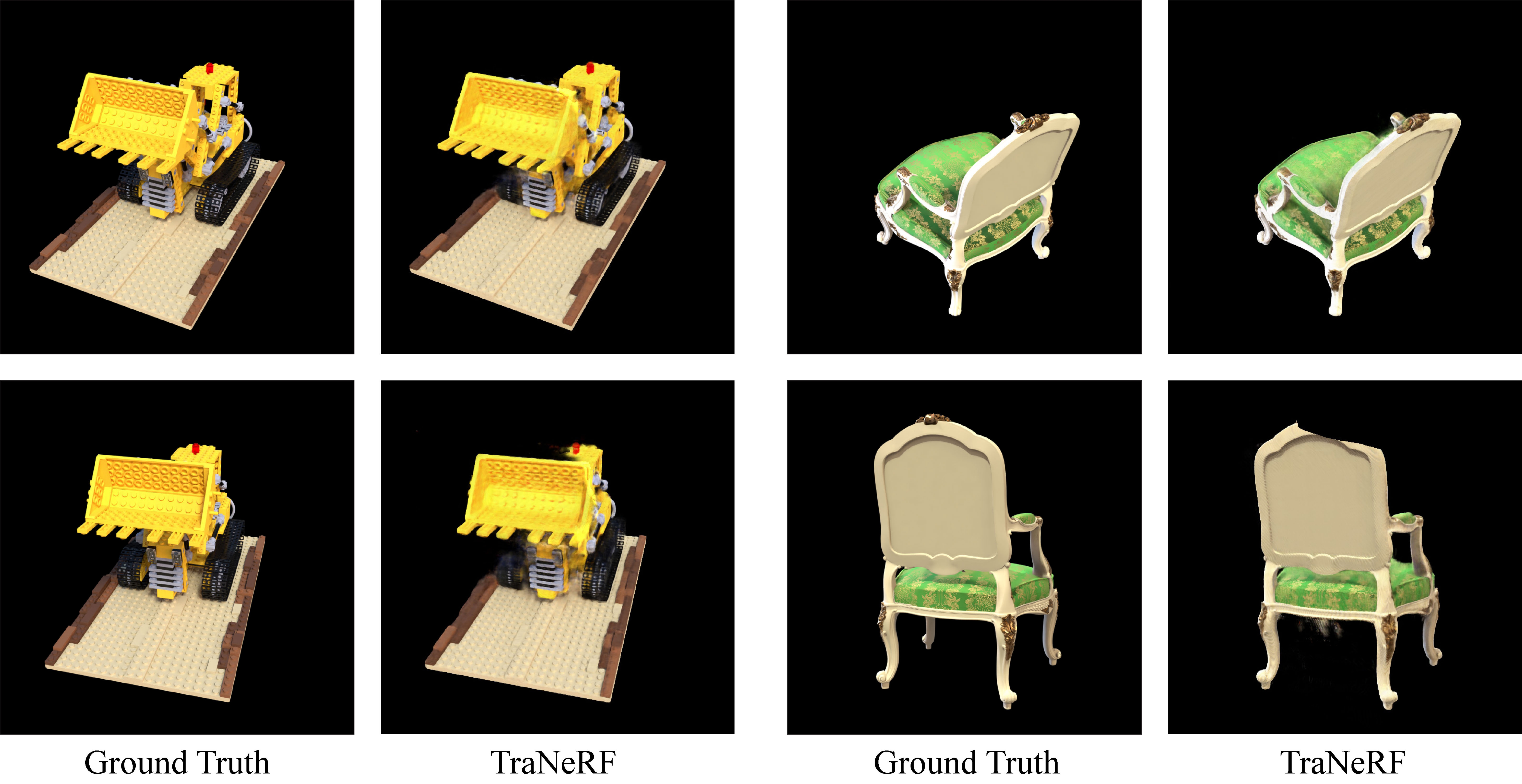}
	
	\caption{
		Two examples of the view-dependent artefacts in $360^\circ$ setting.
	}
	\label{fig:artifacts}
\par\medskip
\centering
	\includegraphics[width=0.85\textwidth]{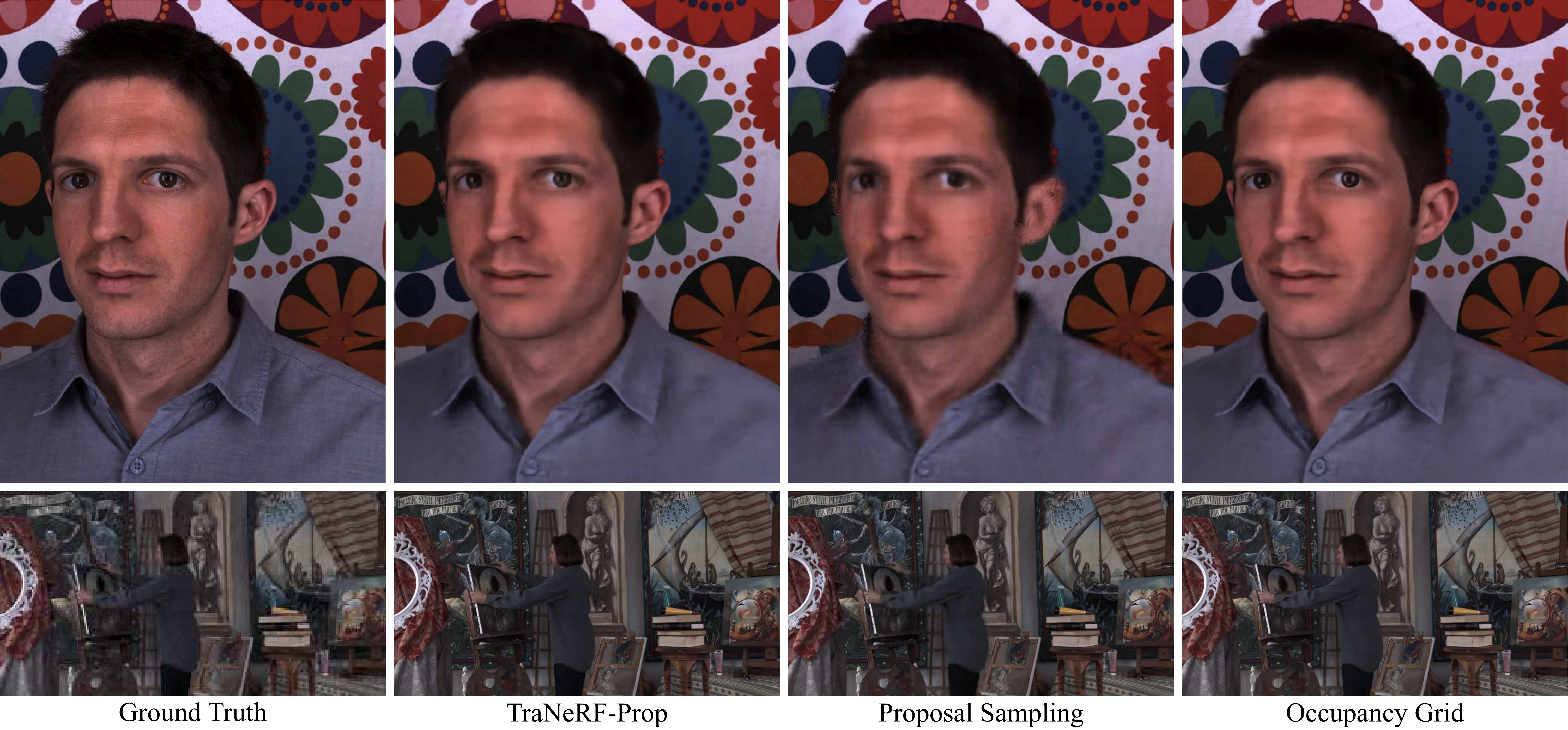}
	
	\caption{
		Supplemental qualitative comparisons between TraNeRF-Prop, standard proposal sampling, and the occupancy grid baseline on the Technicolor~\cite{sabater2017dataset} dataset.
	}
	\label{fig:suppl_exp2_dy}
\end{figure*}

We provide additional qualitative comparisons for both experiments. For direct scene fitting (Sec.~\ref{sec:exp-poc}), Figure~\ref{fig:suppl_blender} shows supplemental results on the Realistic Synthetic $360^\circ$~\cite{mildenhall2020nerf} dataset, and Figure~\ref{fig:artifacts} visualises two extreme examples of the view-dependent artefacts our representation can exhibit in this setting. These artefacts do not appear in all scenes, and when present, are typically limited to a small subset of views. We encourage future research to explore strategies for mitigating them. For our proposal sampling application (Sec.~\ref{sec:exp-proposal}), Figure~\ref{fig:suppl_exp2} provides additional qualitative results on static real-world scenes, and Figure~\ref{fig:suppl_exp2_dy} provides the corresponding results on dynamic scenes.

\begin{figure*}[!tp]
	\centering
	\includegraphics[width=\textwidth,height=0.86\textheight,keepaspectratio]{figures/suple_comp_exp2.pdf}
	
	\caption{
		Supplemental qualitative comparisons between TraNeRF-Prop, standard proposal sampling, and the occupancy grid baseline on static scenes.
	}
	\label{fig:suppl_exp2}
\end{figure*}
	
\end{document}